# Creation Method of Komorebi Design Using Deep Learning and Evolutionary Algorithm

**Keita Kado[1,*], Jun Toba[2], and Jun Munakata[1]**

*[1] Graduate School of Engineering, Chiba University, Chiba, Japan*

*[2] Graduate School of Science and Engineering, Chiba University, Chiba, Japan*

** Corresponding author: kado@chiba-u.jp (ORCID: 0000-0002-1983-676X)*

**Abstract —** This study proposes an optimization method based on qualitative scores, specifically focusing on the similarity to nature-like features. The key to the proposed method is the utilization of a deep neural network trained for classifying depth images of objects, including natural objects. An evolutionary algorithm is employed to explore the parameters of a generative algorithm to minimize the loss. A test themed on "Komorebi-like-design" demonstrated a strong correlation between the losses and the results of a paired comparison method experiment using images generated by the proposed method.

## 1. Introduction

In the field of architecture, designers frequently attempt to create forms by drawing inspiration from natural objects. Value is often placed on evoking a sense of nature even within artificial structures, and algorithms that generate geometry (hereafter referred to as generative algorithms) frequently incorporate properties of natural phenomena such as organic curves, growth rules, and recursion.

On the other hand, evolutionary algorithms are also widely used to optimize the geometry of architectural components. In an evolutionary algorithm, parameters of a generative algorithm are explored to maximize (or minimize) scores along predefined evaluation axes. At present, however, these evaluation axes are generally limited to quantitative metrics such as solar heat gain or fabrication cost, and final design decisions are typically made by selecting among candidates with high optimization scores. We considered whether incorporating "nature-likeness" into such evaluation axes could lead to a novel design methodology.

In this study, we train a deep learning model on a multi-class classification task that includes natural objects, and propose an evolutionary optimization method that incorporates the degree to which the deep learning model classifies a generated form as a specific natural object as an evaluation axis. As the target natural phenomenon, we selected "Komorebi" (sunlight filtering through foliage), which is frequently referenced in architectural design—specifically focusing on "branches and leaves that are expected to produce pleasant dappled light."

## 2. Overview of the Study

As illustrated in Fig. 1, this study attempts to generate designs that evoke Komorebi by combining an image classification network that learns "Komorebi-likeness" with evolutionary optimization incorporating its evaluation. In addition, we conduct a subjective evaluation experiment using the paired comparison method on designs generated by the proposed method to examine its effectiveness.

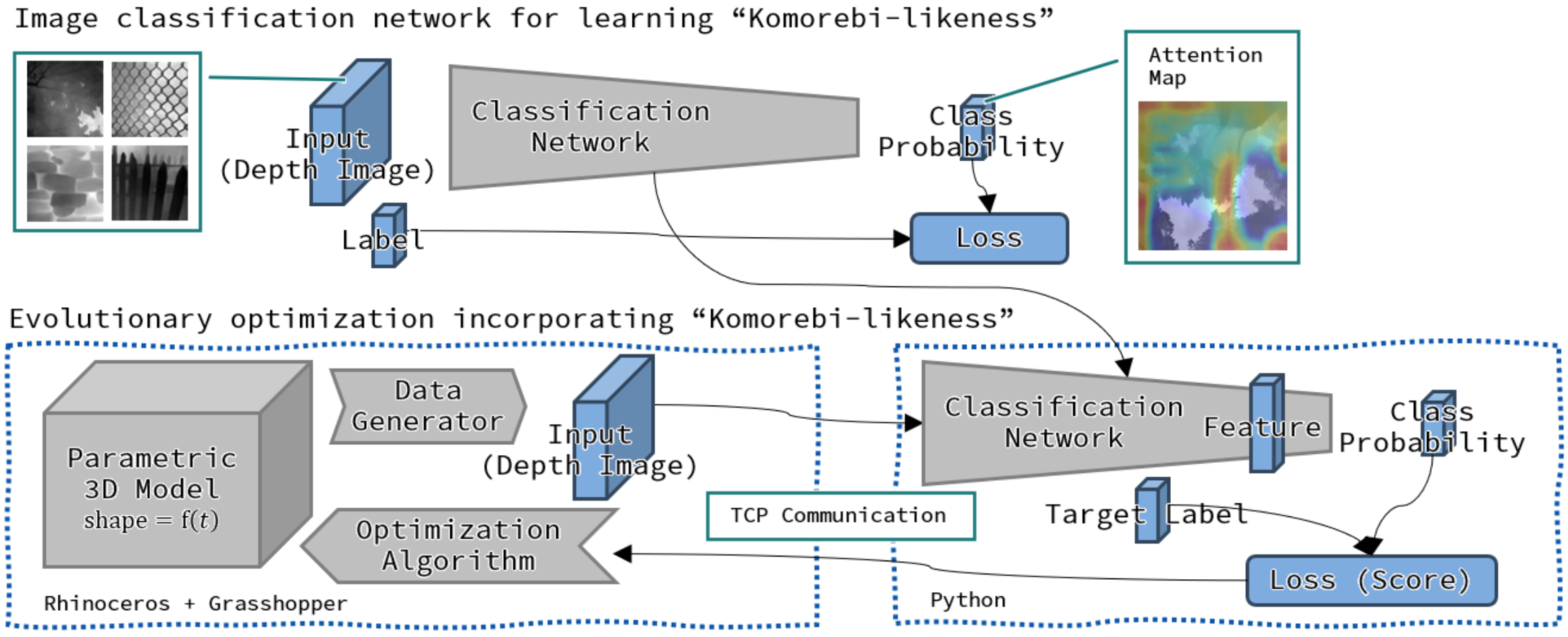

**Fig. 1.** Overview of the proposed method.

## *2.1. Related Work*

In deep learning, image classification—recognizing what an input image depicts—is a well-established task. Conventionally, such classification relied on rule-based approaches that extracted analytical image features such as color distributions and evaluated them according to manually defined rules. In contrast, machine-learning approaches using deep learning automatically learn the features necessary for classification, which can also be viewed as the ability to handle abstract and qualitative characteristics. In the architectural domain, Yoshimura et al. [1] trained a deep learning model to identify architects from photographs of architectural works and analyzed the extracted features. By plotting the extracted feature vectors, they demonstrated that common stylistic keywords shared across architects, such as "High-Tech architecture" and "Prairie Style," emerge from their distribution.

Deep learning has also been applied to generative tasks, with Generative Adversarial Networks (GANs) [2] being a representative method. A GAN consists of a discriminator network and a generator network trained adversarially—the generator learns to deceive the discriminator while the discriminator learns to distinguish real from fake—enabling the generation of synthetic images closely resembling training data. Yamada et al. [3] used a GAN to generate architectural facade-like images inheriting stylistic qualities, such as a "Villa Savoye in the style of the Church of Saint-Pierre," demonstrating that although the generated images do not satisfy architectural functions or constraints, they can be useful for divergent ideation.

Generative tasks using deep learning have advanced rapidly. In 2022, Stable Diffusion [4], an image generation model based on diffusion models that synthesizes detailed images from text prompts, was introduced. Because its source code and web applications were made publicly available, allowing anyone to easily utilize AI for design, Stable Diffusion attracted considerable attention. Owing to the high visual fidelity of generated images and the ability to exert a degree of control via text or image inputs, applications of generative AI have also begun to be explored in architecture, including workshops such as "Challenge 2022 Image Generation AI," organized by the Architectural Informatics Society (AIS) where participants designed collective housing using generative AI, posted their work on image-sharing social media, and received online critiques [5].

Broadly speaking, applications of generative AI in architecture can be organized along two axes: divergent generation of design ideas and advanced automation. Regarding the former, while comprehensive reports on specific architectural design methodologies and their effects remain scarce, Inada [6] examined the usefulness of Stable Diffusion as a design reference tool and reported that the generated images possess sufficient quality to serve as reference imagery during the conceptual planning phase. Regarding the latter, AiCorb® developed by Obayashi Corporation et al. [7] is a notable example; given a facade sketch such as a curtain wall, it automatically generates design patterns and 3D models for design studies. Across both axes, although generated images (and 3D models) contribute to early-stage proposals and consensus building, common challenges include local visual inconsistencies and the need for domain knowledge to reinterpret and reconstruct the outputs so that they satisfy architectural functions and constraints.

This study proposes a method that combines deep learning with optimization via an evolutionary algorithm. Specifically, an image classification network is trained to recognize "Komorebi-likeness," and its output is applied as an evaluation axis for the evolutionary algorithm. The novelty of this approach lies in generating designs through a generative algorithm (a rule-based approach that readily accommodates architectural functions and constraints) while optimizing them using an evaluation axis powered by deep learning (a machine-learning approach capable of handling abstract, qualitative "Komorebi-likeness"). Furthermore, because this evaluation axis can be combined with conventional quantitative objectives such as solar heat gain or fabrication cost to perform multi-objective optimization, the proposed method offers broad extensibility.

## 3. Image Classification Network for Learning "Komorebi-likeness"

To learn "Komorebi-likeness," an image classification network (Fig. 2) is trained on a multi-class classification task that includes a Komorebi class. Because "Komorebi-likeness" in this study refers to "branches and leaves that are expected to produce pleasant dappled light" and focuses on the geometry seen when looking up at a tree canopy, depth images are used as the training data. The reasons for adopting depth images are summarized as follows:

- To focus on geometric/shape information rather than color information present in standard RGB images.
- Because relying on color (or shading) information would make the evaluation heavily dependent on the rendering quality of the generated 3D models.

For the network architecture, we combine a standard Convolutional Neural Network (CNN) for image classification with an Attention Branch Network (ABN) [8]. Using ABN enables visualization of the regions attended to during classification (Attention Maps), allowing us to verify where the network focuses during inference. In this study, we iteratively adjusted the architecture of the deep learning model and the number of classes while inspecting the Attention Maps to determine suitable model settings for properly recognizing Komorebi-likeness.

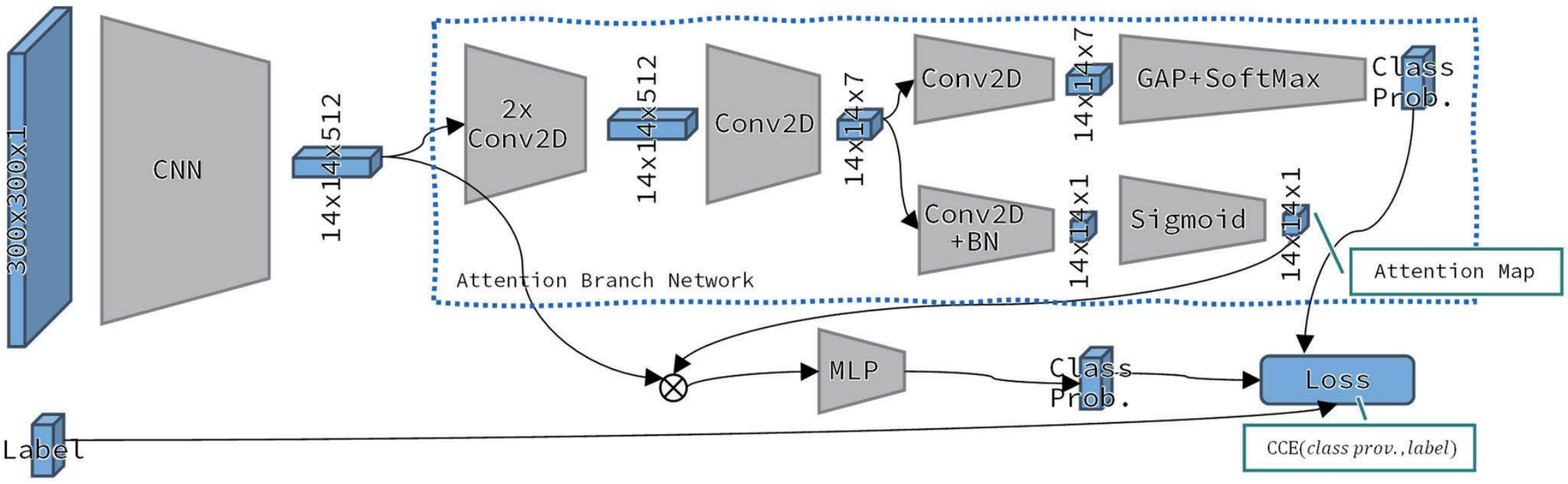

**Fig. 2.** Classification network for learning "Komorebi-likeness."

### *3.1. Training*

The depth images used for training were obtained by converting photographs captured with a monocular camera into depth images using a monocular depth estimation model [9]. Approximately 200 photographs of Komorebi were taken by the authors, while images of artificial objects were appropriately selected from ImageNet (an image dataset for deep learning comprising 1,000 classes and 14 million labeled images) [10]. After depth conversion, each Komorebi depth image was cropped to a size where leaf shapes and openings were clearly recognizable, followed by min–max normalization of depth values (mapping the minimum/nearest value to 0 and the maximum/farthest value to 1) (Fig. 3). Cropping was performed after depth conversion because the depth estimation model achieves higher accuracy on higher-resolution inputs. After normalization, images exhibiting noticeable noise, blur, or poor depth estimation quality were excluded from the training dataset. Images of the other classes were similarly cropped and normalized after depth estimation to form the dataset. Training was conducted under the following configuration:

- Number of classes: 7 (Komorebi, Fence [wire-mesh fence], Dining Table, Library, Monastery, Sliding Door, and Stone Wall).
- Number of images per class: approximately 1,000 (700 for training, 150 for validation, and 150 for testing).
- Image resolution: 300 × 300 pixels, 1 channel.

Fig. 4 shows an example of an Attention Map obtained from the model trained with the above settings. Regions that contribute more strongly to classifying the image as Komorebi are displayed in red. Observing Fig. 4 (right), first, the overlapping foliage around the periphery of the image contributes strongly. This is likely because, compared with other classes, Komorebi images tend to have large depth values corresponding to sky openings in the interior and smaller depth values (closer foliage) around the image periphery. Second, the dense foliage extending from the lower portion toward the center is also highlighted in red, indicating that the overlapping of branches and leaves contributes to the classification as well. Ikeda et al. [11] reported from impression evaluations of actual Komorebi that leaf shape characteristics—such as leaf density and leaf contours—are perceived favorably, and a qualitative commonality can be observed with our Attention Map results. Concluding that this model architecture and class configuration are sufficient to recognize these features, we adopted this trained model for the optimization stage.

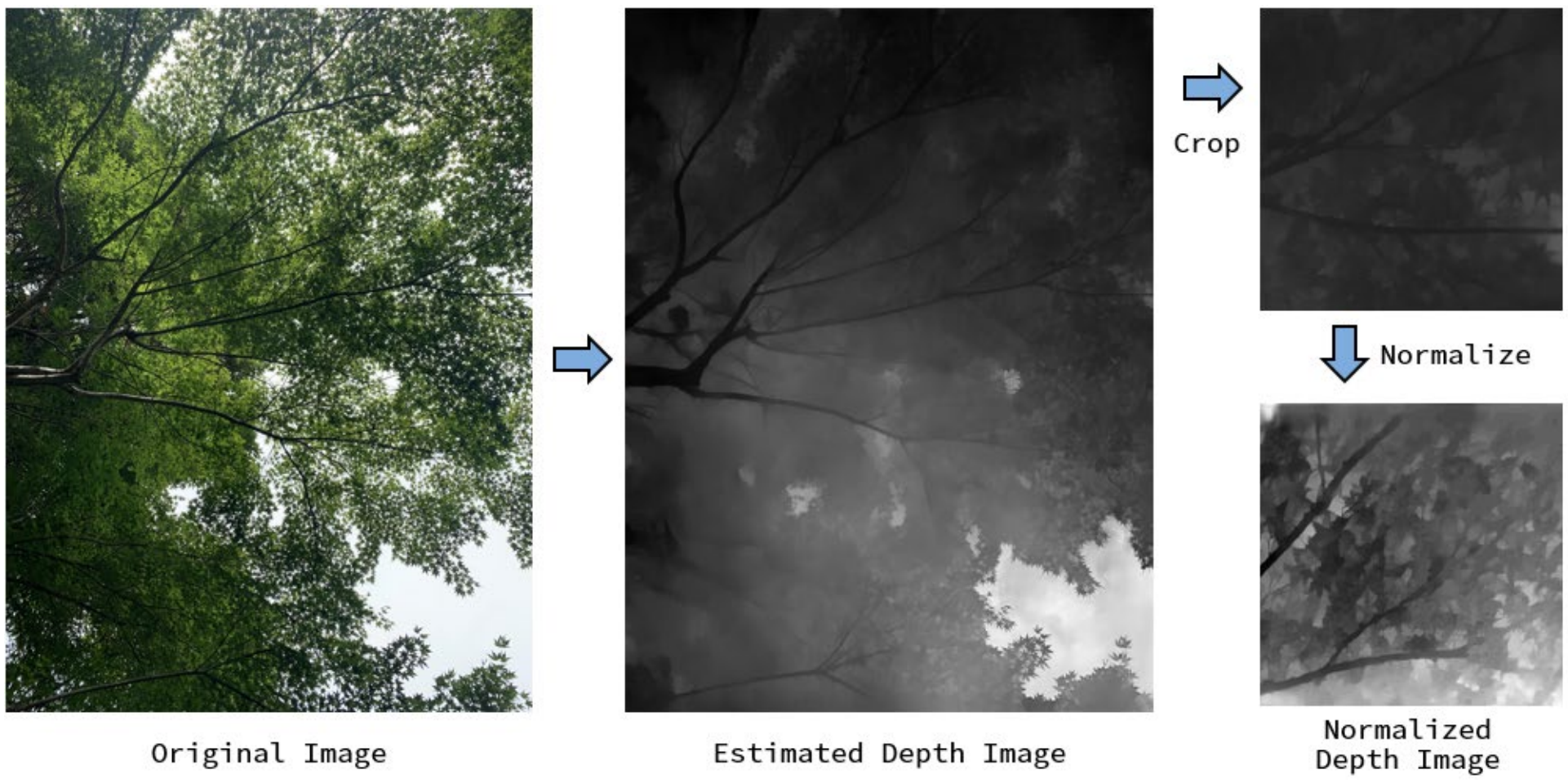

**Fig. 3.** Creation of Komorebi training data.

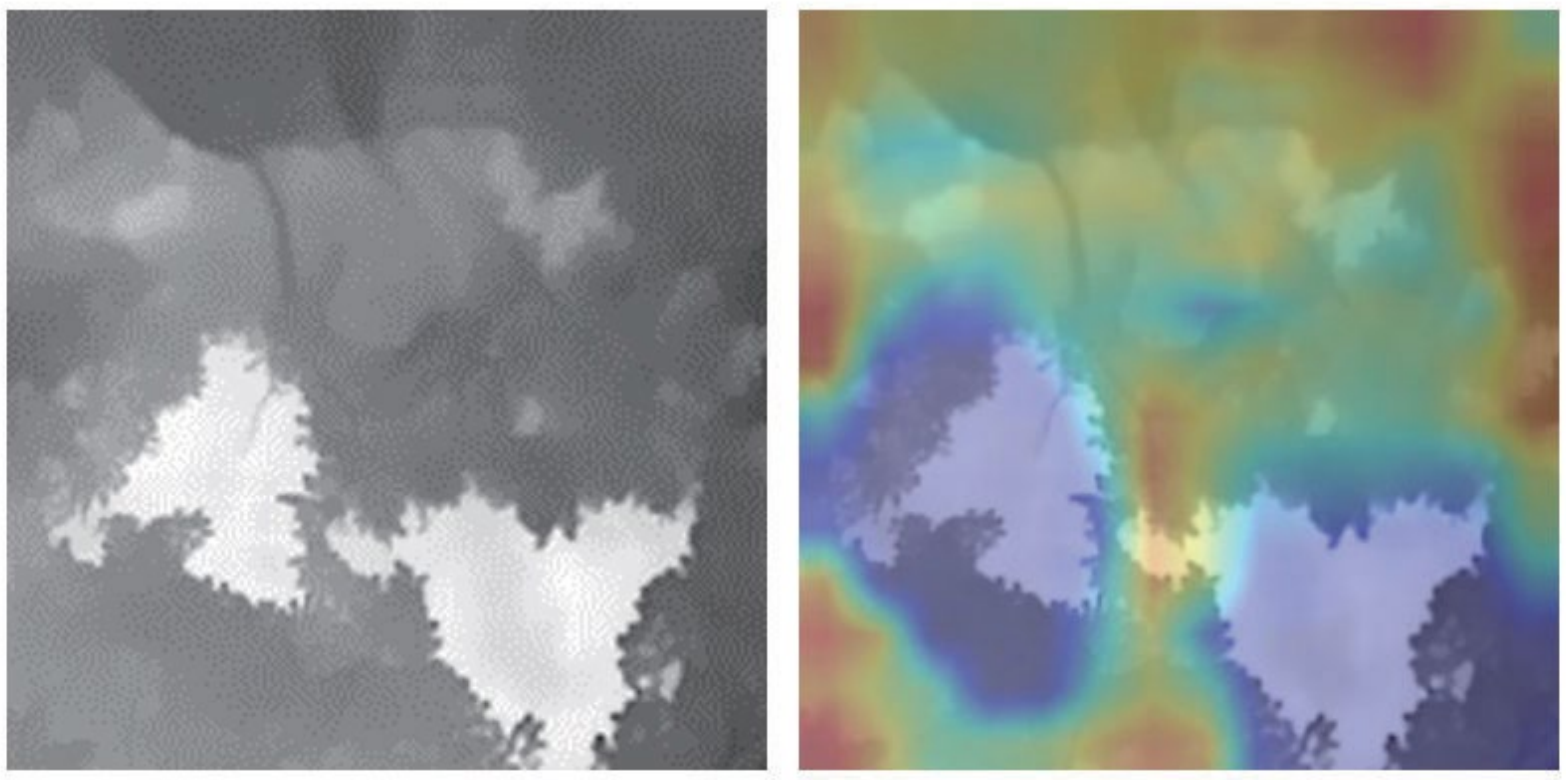

**Fig. 4.** Example of an Attention Map.

## 4. Optimization Incorporating Deep Learning Evaluation

3D modeling and optimization were performed in Rhinoceros 7 (Robert McNeel & Associates) and Grasshopper. To execute deep learning evaluation (steps (1)–(3) below), we developed custom components to convert generated 3D models into depth images and to communicate via TCP with a Python program running the deep learning model. Specifically, the TCP communication component performs steps (1) and (3) in the following workflow:

(1) Upon receiving the depth image of a 3D model, the component transmits the image to the Python program via TCP.

(2) The Python program computes the loss of the received depth image with respect to the Komorebi class and returns the value via TCP.

(3) The Grasshopper component receives the returned loss and passes it to the optimization algorithm as the current fitness value.

Here, the loss $L$ was defined as the cross-entropy loss between the predicted probability distribution $Y$ and the ground-truth label $Y_t$, as given in Eq. (1):

$$L(Y, Y_t) = -\sum_k Y_t(k) \log(Y(k)) \tag{1}$$

### 4.1. Generative Algorithm and Depth Image Generation

As a generative algorithm for verification, we designed a three-layer arrangement of panels composed of Voronoi-like polygons (Fig. 5). For each panel, the optimization parameters were the number of polygons, the ratio of polygons designated as openings (holes), and an offset that varies the spatial pattern of those openings. Specifically, with a fixed random seed, a random value x ($0 \leq x \leq 1$) was pre-assigned to each polygon (each Voronoi site candidate), and the offset parameter was added to it (subtracting 1 if the sum exceeded 1); polygons whose resulting value fell below the opening-ratio threshold became openings. While it remains open to discussion whether exploring such an offset constitutes optimization in the strictest sense, parameter search is nevertheless guided by the deep learning evaluation metric, which we consider sufficient to demonstrate the effectiveness of the proposed method. Slight random rotations were also applied to each panel. Although this algorithm does not directly generate tree geometry, it was intended to be capable of producing designs reminiscent of overlapping branches and leaves. Depth images were captured from a camera (viewpoint) positioned directly facing the panels. Because the depth images used for training were generated via monocular depth estimation and subsequently normalized, they represent relative depth differences and distributions rather than absolute metric distances; therefore, the influence of camera distance and field of view during capture is considered minor.

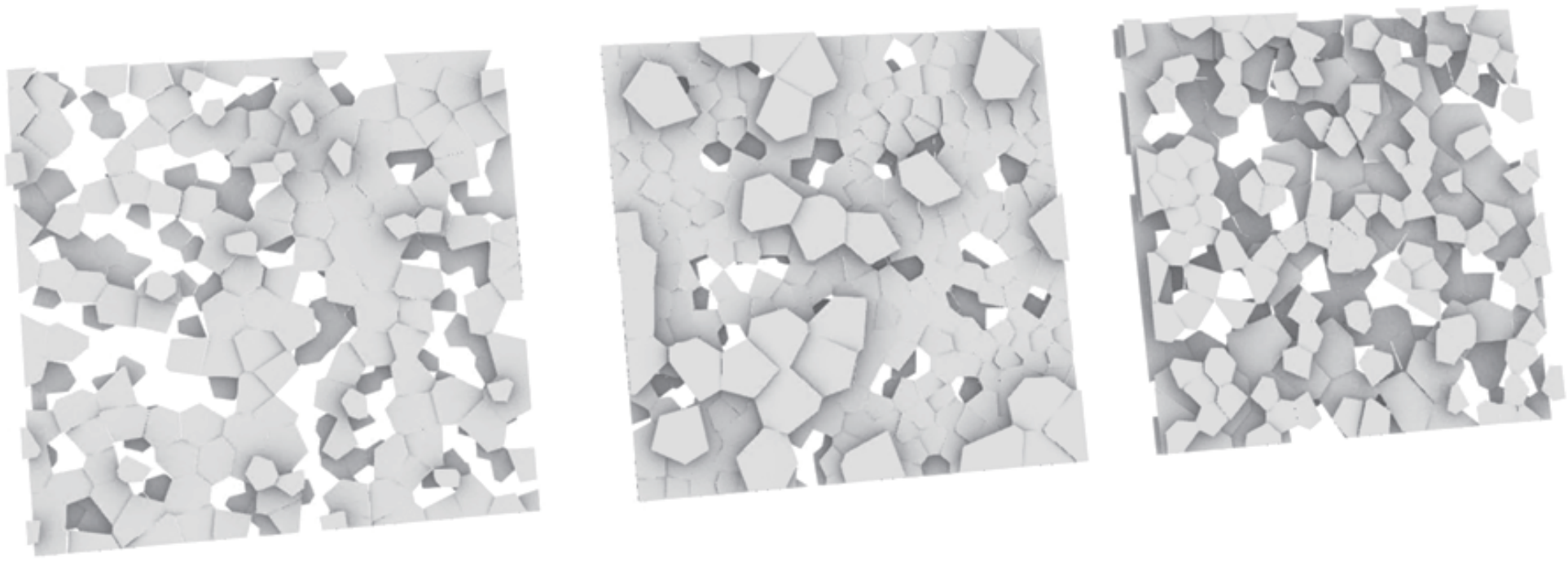

**Fig. 5.** Examples of shapes generated by the generative algorithm for verification.

## *4.2. Example of Optimization*

Fig. 6 illustrates the process of single-objective optimization using the degree to which the deep learning model classifies the depth image as Komorebi (i.e., the loss) as the evaluation axis. As generations progress, the loss converges toward 0, yielding 3D models that the deep learning model evaluates as Komorebi-like.

Shapes with large losses (Fig. 6, left) tended to have few and small openings in the first layer, or conversely, excessively large openings, along with few passages opening through to the background. Once the loss dropped below 1.0 (Fig. 6, center), shapes with numerous openings through to the background began to appear. As the loss decreased further (Fig. 6, right), in addition to background openings, numerous regions where the layers overlapped intricately became evident. Moreover, a high loss implies that the model classified the shape into another class. Checking which classes received high probabilities revealed that high-loss shapes were classified as Sliding Door or Stone Wall, likely because the scarcity of openings or the presence of overly large openings shared visual characteristics with those classes.

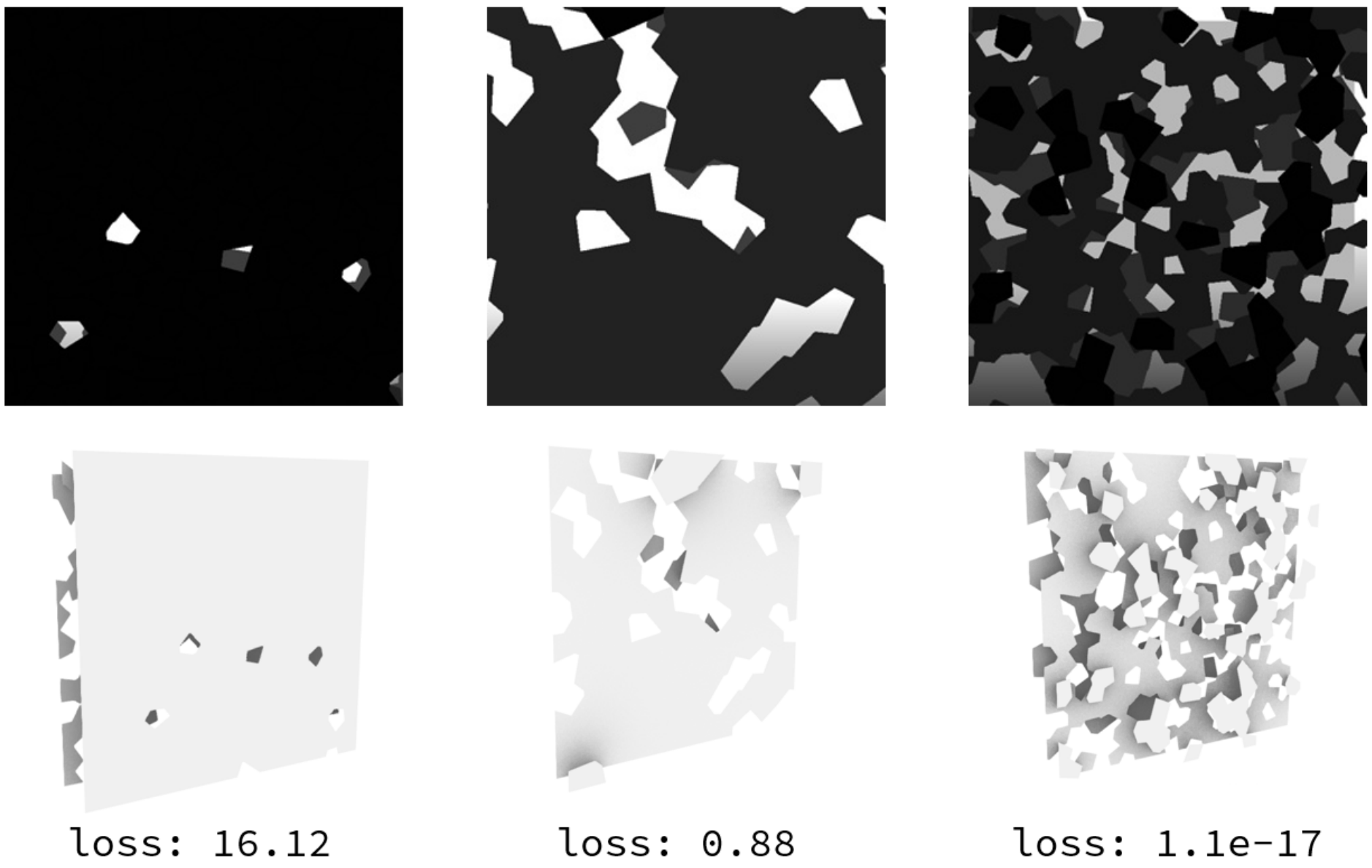

**Fig. 6.** Example of changes in depth images and corresponding 3D shapes during optimization (shown without per-panel rotation).

## 5. Subjective Evaluation Experiment

To analyze the relationship between the shapes generated through optimization, their loss values, and human visual impressions, we conducted a subjective evaluation experiment. Six shapes with different loss values generated by the proposed method were presented in all possible pairs, and participants were asked to vote via the paired comparison method on "which shape is more likely to produce Komorebi-like light (light filtering through branches and leaves)," after which the vote counts were analyzed relatively. The shapes presented to participants and their loss values are shown in Fig. 7. Although Fig. 7 arranges the shapes in order of vote count, the presentation order during the experiment was randomized. Additionally, to enable analysis via feature embeddings, we used a deep learning model augmented with metric learning (a method of performing inference based on distances between feature representations, implemented with CosFace [12]). We consider that incorporating metric learning had no significant effect on model training or the generated shapes.

### *5.1. Results and Analysis*

Responses were collected from 14 architecture students (8 male, 6 female). The vote distribution (210 votes in total) and rankings are shown below each of the six shapes in Fig. 7. The vote counts represent the relative likelihood of each shape being selected among the candidates. Examining the loss values, A (1st place) had the second-lowest loss, B (2nd place) had the third-lowest, and C (3rd place) had the lowest loss. From 4th place onward, vote counts dropped into the teens, indicating a sharp divide between C and D (4th place). Inspecting the geometry, A, B, and C contain openings dotted among fine polygons, whereas D, E (5th place), and F (6th place) generally have very few openings. These openings appear to strongly influence whether a design evokes a sense of Komorebi.

Comparing the geometry among A, B, and C, shape B includes a second-layer panel composed of large polygons, which likely contributed to its higher loss. In the impression evaluation, however, B and C received nearly the same number of votes, with B scoring slightly higher due to its more numerous and larger openings; this suggests that the distribution and size of openings had a major influence on human impressions.

Meanwhile, although B and D have similar loss values, their geometries differ substantially. This can be explained by plotting their feature vectors, as shown in Fig. 8: B was confused with Stone Wall, whereas D was confused with Fence, resulting in higher losses for both. Subjectively, one can indeed perceive a fence-like fineness and regularity in D. This suggests the possibility that optimization can incorporate the essence (distinctive features) of a specific target class even when not explicitly encoded in the generative algorithm.

The paired comparison subjective evaluation confirmed that on the psychological scale of perceiving Komorebi-likeness from geometry, shapes with smaller losses tend to be selected relatively more often, while shapes with higher losses tend to be selected less often. However, because B—which had a moderate loss—also received a high number of votes, the magnitude of the loss does not align completely with the psychological scale. This discrepancy is likely attributable to bias in the Komorebi images used to train the classification network. Most of the Komorebi training images were photographed looking up at branches and leaves several meters above the ground, as shown in Fig. 3, and did not include images where individual leaves appear large. Expanding the training dataset to include close-up photographs of foliage would likely allow shapes with some large polygons, such as B, to also be recognized as Komorebi-like with lower loss. Nevertheless, assuming the proposed method is used in actual architectural design, designers would typically select preferred forms from among candidates with low loss. Since the present verification confirmed a clear tendency for low-loss shapes to be favored, the method can be judged sufficient for practical use.

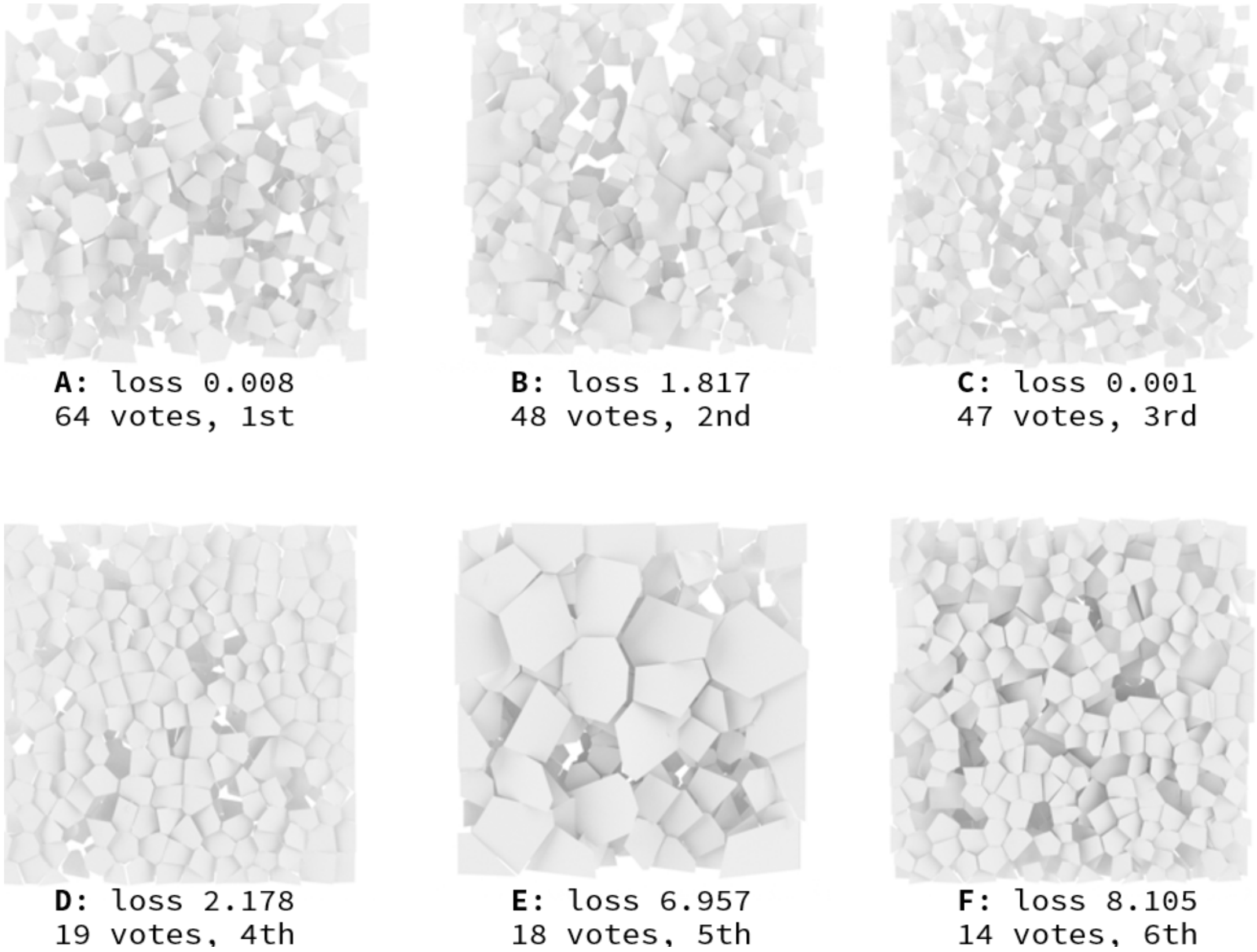

**Fig. 7.** Shapes used in the subjective evaluation experiment, along with their loss values, vote counts, and rankings.

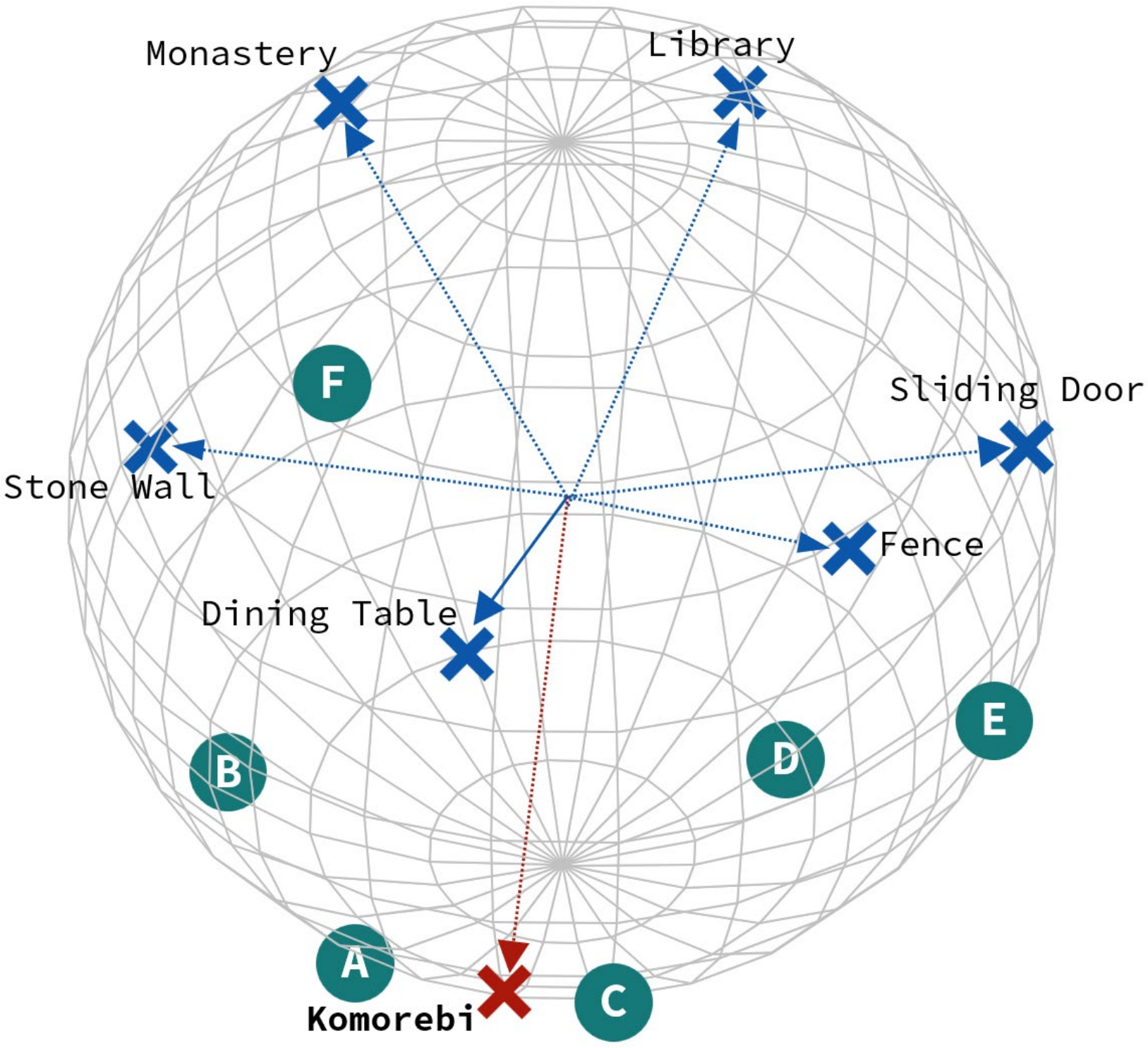

**Fig. 8.** Feature vectors of each shape and representative vectors of each class (A–F denote the feature vectors of each shape and crosses denote the representative vectors of each class; higher cosine similarity corresponds to higher class probability).

### *5.2. Optimization Using Similarity to a Specific Komorebi Image as the Evaluation Axis*

While the optimizations described above used the classification loss for the Komorebi class as the evaluation axis, it is also possible to use the similarity to the feature vector of a specific target depth image as the evaluation axis. Fig. 9 shows an example of optimization (right) performed to maximize feature similarity with a target Komorebi depth image (left). Observing the resulting form, it exhibits an opening in the central region similar to the target depth image. Optimization guided by such "similarity to a specific target" is considered effective when refining a design. Moreover, in this example, the generative algorithm retains the Voronoi edges as structural frames so that no polygons remain floating.

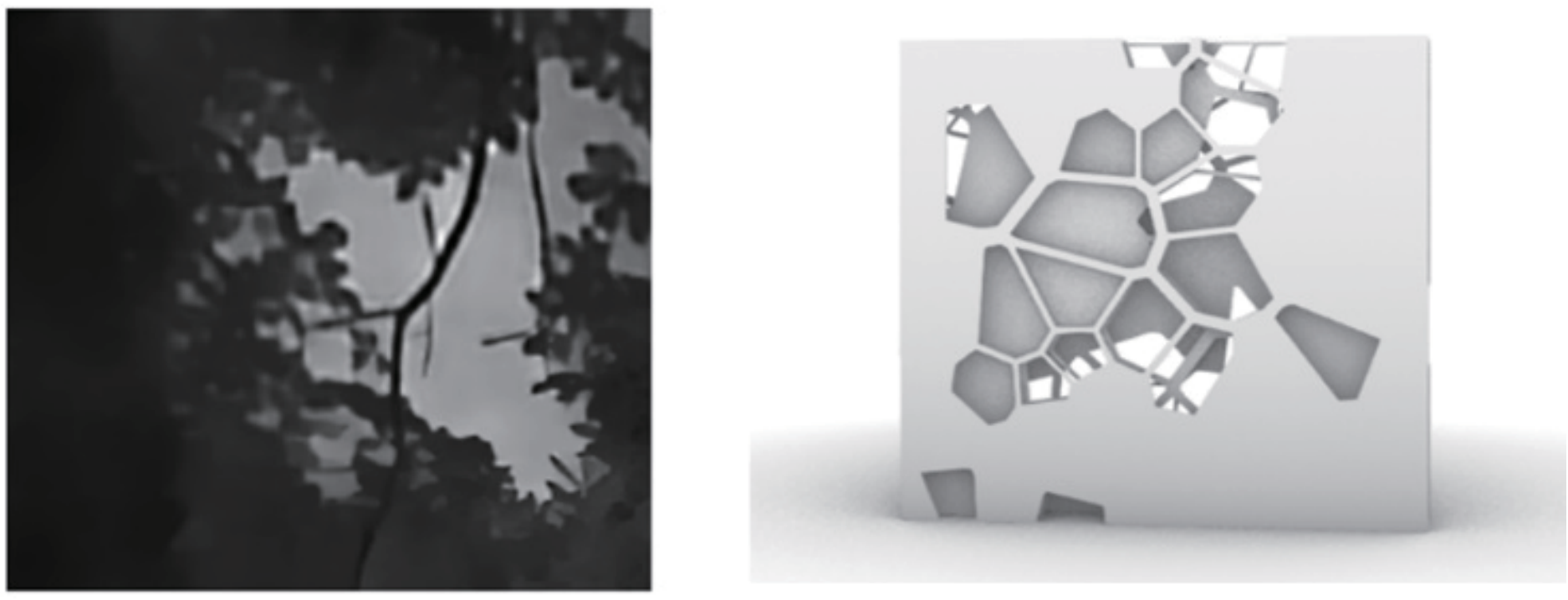

**Fig. 9.** Example of optimization (right) targeting a specific depth image (left).

## 6. Conclusion

Fig. 10 shows examples of applying the proposed method to the design of architectural components such as facades and roof shades. The upper row of Fig. 10 uses Voronoi edges as frames, as in Fig. 9. The lower row is based on a triangular grid, where the number of triangles and the opening ratio are used as parameters. In both cases, optimization for Komorebi-likeness was performed on 2 m × 2 m panel units, and several high-scoring (low-loss) panels were combined to form a full facade. Both the Voronoi-based design (upper row) and the triangular-grid design (lower row) confirm that forms evoking the overlapping and openings of branches and leaves can be generated within the constraints of each generative algorithm.

Focusing on the ability of deep learning to handle abstract and qualitative features, this study trained a deep learning model to recognize a natural phenomenon—specifically Komorebi-likeness—and proposed an optimization method using the degree to which the model classifies a form as Komorebi as the evaluation axis. Shape optimization using this method demonstrated that forms evoking overlapping foliage and dappled openings can be generated. Furthermore, a paired comparison experiment analyzing the relationship between loss values and human impressions confirmed that shapes with lower loss tend to score higher on the psychological scale of Komorebi-likeness, validating the proposed method. We also demonstrated that designs resembling a specific target depth image can be obtained by optimizing for target feature similarity, and that Komorebi-like designs can likewise be generated using generative algorithms based on framed Voronoi boundaries or triangular grids.

Future work includes improving the deep learning model and the training dataset. In this study, depth images were used as input; however, a single depth image represents geometry from only one viewpoint, and incorporating views from multiple viewpoints will be appropriate when dealing with three-dimensional forms. In addition, enriching the training dataset—including increasing the number of classes in the classification task—is expected to further improve alignment with human psychological scales.

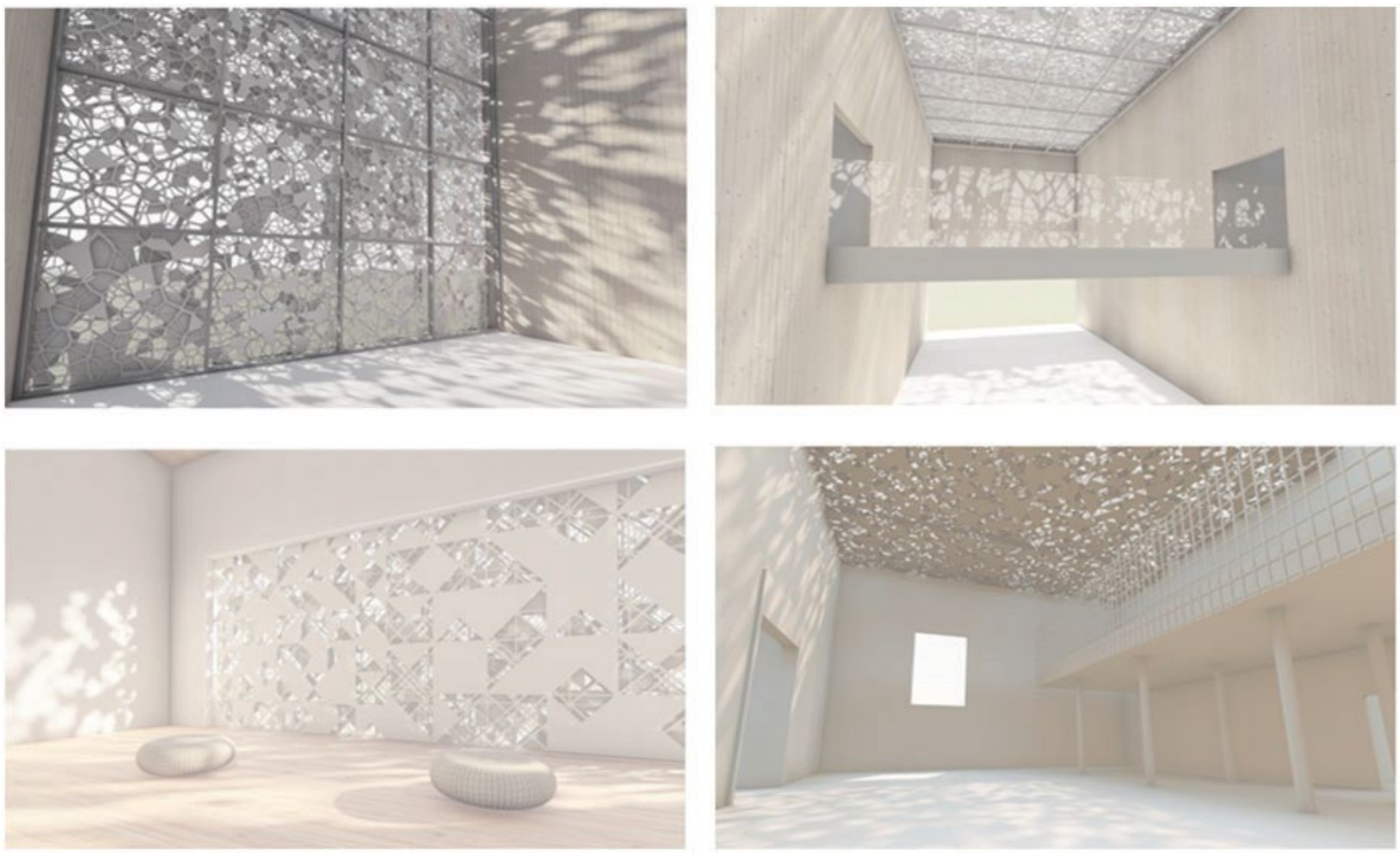

**Fig. 10.** Examples of applying the proposed method to architectural facades and panels.

## References

[1] Yoshimura, Y., et al. (2019). Deep Learning Architect: Classification for Architectural Design Through the Eye of Artificial Intelligence. In Computational Urban Planning and Management for Smart Cities (CUPUM 2019).

[2] Goodfellow, I. J., et al. (2014). Generative Adversarial Nets. Advances in Neural Information Processing Systems (NIPS), pp. 2672–2680.

[3] Yamada, S., et al. (2020). Creation and verification of deep-learning-based design AI: Image generation of cityscapes and building facades. Journal of Architecture and Planning (Transactions of AIJ), Vol. 85, No. 770, pp. 987–995. (in Japanese)

[4] Rombach, R., et al. (2022). High-Resolution Image Synthesis With Latent Diffusion Models. Proceedings of the IEEE/CVF Conference on Computer Vision and Pattern Recognition (CVPR), 2022.

[5] Architectural Informatics Society (AIS). Challenge 2022: Image Generation AI. https://ais-j.org/challenge_2022/ (accessed February 15, 2023).

[6] Inada (2022). Implementation of automatic image generation AI using Stable Diffusion and its application to design reference. Proceedings of the 45th Symposium on Computer Technology of Information, Systems and Applications, AIJ, 2022. (in Japanese)

[7] Obayashi Corporation (2022). AiCorb® Press Release. https://www.obayashi.co.jp/news/detail/news20220301_3.html (accessed February 15, 2023).

[8] Fukui, et al. (2019). Attention Branch Network: Learning of Attention Mechanism for Visual Explanation. Proceedings of the IEEE/CVF Conference on Computer Vision and Pattern Recognition (CVPR), 2019.

[9] Miangoleh, S. M. H., et al. (2021). Boosting Monocular Depth Estimation Models to High-Resolution via Content-Adaptive Multi-Resolution Merging. Proceedings of the IEEE/CVF Conference on Computer Vision and Pattern Recognition (CVPR), 2021.

[10] ImageNet. https://www.image-net.org/ (accessed February 15, 2023).

[11] Ikeda, et al. (2007). Study on recognition and impression evaluation of Komorebi. Summaries of Technical Papers of Annual Meeting, Architectural Institute of Japan (Kyushu), pp. 65–68. (in Japanese)

[12] Wang, H., et al. (2018). CosFace: Large Margin Cosine Loss for Deep Face Recognition. Proceedings of the IEEE/CVF Conference on Computer Vision and Pattern Recognition (CVPR), 2018.